\documentclass[10pt,twocolumn,letterpaper]{article}
\usepackage[pagenumbers]{cvpr}
\usepackage{pifont}
\newcommand{\cmark}{\textcolor[rgb]{0,0.6,0}{\ding{51}}}
\newcommand{\xmark}{\textcolor[rgb]{0.7,0,0}{\ding{55}}}
\usepackage{colortbl}
\usepackage{cuted}
\usepackage{placeins}

\definecolor{cvprblue}{rgb}{0.21,0.49,0.74}
\usepackage[pagebackref,breaklinks,colorlinks,allcolors=cvprblue]{hyperref}

\title{DexMem: Powering Dexterity with Visual and Tactile Memory}
\newcommand{\mailpart}[2]{\href{mailto:#1}{\textcolor{black}{#2}}}
\author{\shortstack[c]{%
  \textbf{Haiyang Sun\textsuperscript{1,*}, Haoxiao Wang\textsuperscript{1,*}, Junming Chen\textsuperscript{1,*}, Jingkun Yi\textsuperscript{1}, Minrui Huang\textsuperscript{1},}\\
  \textbf{Wenyou Yi\textsuperscript{1}, Tianle Liang\textsuperscript{1}, Hao Chen\textsuperscript{1}, Zhou Zhao\textsuperscript{1,\textdagger}}\\[2pt]
  \textsuperscript{1}Zhejiang University, Hangzhou, China\\
  {\small\ttfamily
    \{\mailpart{sunsealucky@zju.edu.cn}{sunsealucky},
    \mailpart{22551003@zju.edu.cn}{22551003},
    \mailpart{3240106190@zju.edu.cn}{3240106190},
    \mailpart{22471163@zju.edu.cn}{22471163},
    \mailpart{huangminrui@zju.edu.cn}{huangminrui}\}@zju.edu.cn}\\
  {\small\ttfamily
    \mailpart{22651324@zju.edu.cn}{22651324@zju.edu.cn},
    \{\mailpart{leungtianle@gmail.com}{leungtianle},
    \mailpart{c3236455482@gmail.com}{c3236455482}\}@gmail.com}\\
  {\small\ttfamily\mailpart{zhaozhou@zju.edu.cn}{zhaozhou@zju.edu.cn}}\\
  {\small\textsuperscript{*}These authors contributed equally.\quad
    \textsuperscript{\textdagger}Corresponding author}%
}}
\hypersetup{
  pdftitle={DexMem: Powering Dexterity with Visual and Tactile Memory},
  pdfauthor={Haiyang Sun, Haoxiao Wang, Junming Chen, Jingkun Yi, Minrui Huang, Wenyou Yi, Tianle Liang, Hao Chen, Zhou Zhao}
}

\begin{document}
\maketitle
\setlength{\stripsep}{3pt}
\begin{strip}
    \centering
    \begin{minipage}{0.70\linewidth}
    \centering
    \includegraphics[width=\linewidth,trim=0 9 0 0,clip]{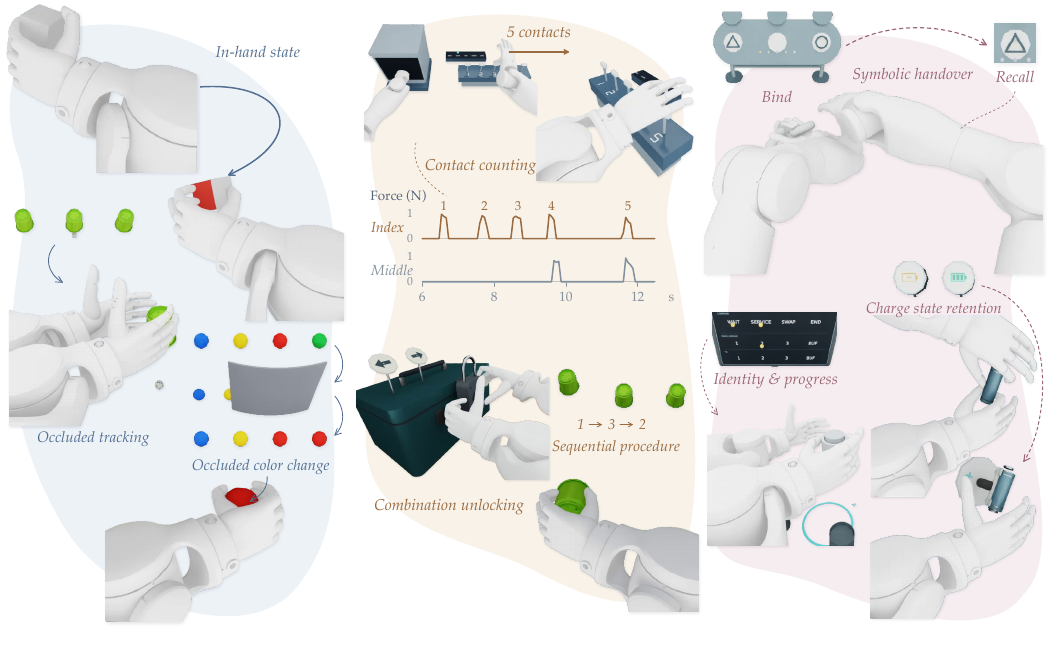}
    \par\vspace{2pt}
    {\small
        \noindent\makebox[0.333\linewidth][c]{(a) State Memory}%
        \makebox[0.333\linewidth][c]{(b) Sequence Memory}%
        \makebox[0.333\linewidth][c]{(c) Identity Memory}\par}
    \end{minipage}\par
    \captionsetup{hypcap=false}
    \captionof{figure}{\textbf{DexMemArena evaluates visual and tactile memory for dexterous manipulation.}
        Nine tasks illustrate state, sequence, and identity memory.}
    \captionsetup{hypcap=true}
    \label{fig:teaser}%
    \label{fig:dexmemarena-overview}%
\end{strip}

\begin{abstract}
Dexterous manipulation requires retaining visual cues and contact events as finger motion hides objects and contact signals are no longer available. Existing robotic memory benchmarks mainly evaluate visual recall and procedural tracking, providing limited coverage of memory during finger interaction and the use of tactile history. We introduce \textbf{DexMemArena}, a benchmark that evaluates visual and tactile memory through 18 simulated tasks across four hand embodiments, supported by 720 demonstration episodes. The tasks cover seven patterns across state, sequence, and identity memory, requiring policies to retain earlier evidence and update remembered information as interactions progress. Standard and Ground Truth Memory settings compare task success with and without explicit text describing the required memory. We also introduce \textbf{DexMemer}, a lightweight policy that combines visual history with sampled fingertip forces or contact interval summaries to predict dexterous actions. DexMemer outperforms all five baselines in average success, reaching 34.6\% in simulation and 37.1\% on seven physical tasks. Across five baseline policies, the best average success rates are 30.7\% in simulation and 32.4\% on the seven physical tasks, with tactile counting and object identity tracking remaining particularly difficult. DexMemArena provides a systematic test of visual and tactile memory, and DexMemer improves dexterous control with a lightweight design. We plan to release the code and benchmark.
\end{abstract}

\section{Introduction}
\label{sec:intro}

Robotic manipulation requires memory when the information needed for a decision is no longer available in the current observation.
During dexterous manipulation, finger motion changes object states, hides visual cues, and produces brief contact signals.
Policies must retain this evidence and update remembered states, counts, and identities as interactions progress.
Recent studies address this need by incorporating interaction history into action prediction~\cite{shi2026memoryvla,sridhar2025memer,yang2026eventvla,torne2026mem,yin2026simplememvla,wang2026vqmemory,niu2026trex}.
Evaluating these abilities requires tasks that test how policies preserve and use visual and tactile evidence after it disappears.

Existing robotic benchmarks evaluate memory through spatial recall, interaction history, counting, and ordered actions~\cite{fang2025sam2act,chung2026liberomem,cherepanov2026mikasa,chen2026rmbench,dai2026robomme,lei2026robomemarena,sun2026memobench,wang2026vqmemory,wang2026bidex100,wang2026dexjoco}.
Dexterous manipulation introduces three demands that these evaluations do not jointly address.
\ding{182}~\textbf{Memory during finger interaction is underexplored.}
Most memory benchmarks use grippers, leaving limited tests of tracking object states as fingers move and occlude them.
\ding{183}~\textbf{Tactile memory is rarely evaluated.}
Contact events must be selected, accumulated, and recalled after the signals end, yet existing tasks mainly test visual or procedural recall.
\ding{184}~\textbf{Multiple memory demands need a common evaluation.}
Tracking a hidden state, counting contacts, and maintaining object identities through handovers require distinct memory abilities. Current dexterous benchmarks lack a dedicated suite spanning these abilities across vision and touch.

We introduce \textbf{DexMemArena}, a systematic benchmark for visual and tactile memory in dexterous manipulation.
It comprises 18 simulated tasks across four hand embodiments, supported by 720 demonstration episodes (\cref{fig:teaser}).
Tasks hide earlier evidence, remove identifying cues, or reset the visible scene before a later decision.
Seven task patterns organize these demands into three categories.
State memory tracks or recalls object states, such as a cube's marked face hidden by the fingers.
Sequence memory retains action order or accumulates relevant events, such as counting index finger taps while ignoring middle finger taps.
Identity memory maintains associations between objects and earlier information, such as tracking labeled samples after labels disappear and samples change hands.
To test the tasks' dependence on memory, we compare Standard evaluation with Ground Truth Memory, which explicitly supplies the required memory as text.
Evaluation of five baseline policies on these tasks and seven physical tasks identifies tactile counting and object identity tracking as major challenges.

To retain the visual and tactile evidence required by these tasks, we introduce \textbf{DexMemer}, a lightweight policy that combines both histories to predict dexterous actions (\cref{sec:dexmemer}).
It supplies tactile history as force samples or contact intervals, encoded as images or text alongside camera images to a shared vision language backbone.
This design supports systematic comparison of tactile representations and makes earlier contact evidence available for control.
On simulated Counting Accumulation, retaining this history raises success from 10.0\% with current touch to 26.7\%.
Overall, DexMemer outperforms all five baselines in average success, reaching 34.6\% over the 18 simulated tasks and 37.1\% over the seven physical tasks.

Our main contributions are summarized below.
\begin{itemize}
  \item We introduce \textbf{DexMemArena}, a benchmark spanning state, sequence, and identity memory across vision and touch, with 18 tasks across four hand embodiments. To our knowledge, DexMemArena is the \textbf{first} systematic benchmark for memory in dexterous manipulation (\Cref{tab:benchmark_comparison}).
  \item We develop \textbf{DexMemer}, which combines visual and tactile histories for dexterous action prediction, and systematically compare tactile representations and sampling rates.
  \item We benchmark six policies on 18 simulated tasks and seven physical tasks. The results reveal a consistent performance gap, with sequence and identity memory remaining more challenging than state memory.
\end{itemize}

\section{Related work}
\label{sec:related_work}

\begin{table*}[t]
  \centering
  \caption{\textbf{Robotic benchmarks with memory tasks.} Multiple embodiments denotes different robot or hand designs in simulation.}
  \label{tab:benchmark_comparison}
  \small
  \setlength{\tabcolsep}{3pt}
  \renewcommand{\arraystretch}{1.12}
  \begin{tabular*}{\textwidth}{@{\extracolsep{\fill}}lccccccccc@{}}
    \toprule
    \textbf{Benchmark} & \shortstack{\textbf{Multiple}\\\textbf{embodiments}} & \shortstack{\textbf{Memory}\\\textbf{content text}} & \shortstack{\textbf{Editable}\\\textbf{RGB replay}} & \shortstack{\textbf{Finger}\\\textbf{control}} & \shortstack{\textbf{Touch}\\\textbf{memory}} & \shortstack{\textbf{In-hand}\\\textbf{memory}} & \shortstack{\textbf{Depth}\\\textbf{input}} & \shortstack{\textbf{Touch}\\\textbf{input}} & \shortstack{\textbf{Bimanual}\\\textbf{tasks}} \\
    \midrule
    RoboCerebra~\cite{han2025robocerebra} & \xmark & \xmark & \cmark & \xmark & \xmark & \xmark & \cmark & \xmark & \xmark \\
    RMBench~\cite{chen2026rmbench} & \cmark & \xmark & \xmark & \xmark & \xmark & \xmark & \cmark & \xmark & \cmark \\
    RoboMME~\cite{dai2026robomme} & \xmark & \xmark & \xmark & \xmark & \xmark & \xmark & \cmark & \xmark & \xmark \\
    MIKASA-Robo~\cite{cherepanov2026mikasa} & \cmark & \xmark & \xmark & \xmark & \xmark & \xmark & \cmark & \xmark & \xmark \\
    MemoryBench~\cite{fang2025sam2act} & \xmark & \xmark & \xmark & \xmark & \xmark & \xmark & \cmark & \cmark & \xmark \\
    RoboMemArena~\cite{lei2026robomemarena} & \xmark & \xmark & \xmark & \xmark & \xmark & \xmark & \cmark & \xmark & \cmark \\
    MEMOBench~\cite{sun2026memobench} & \xmark & \cmark & \xmark & \xmark & \xmark & \xmark & \xmark & \xmark & \xmark \\
    RuleSafe~\cite{wang2026vqmemory} & \xmark & \xmark & \xmark & \cmark & \xmark & \xmark & \xmark & \xmark & \xmark \\
    BiDex-100~\cite{wang2026bidex100} & \cmark & \xmark & \xmark & \cmark & \xmark & \xmark & \cmark & \xmark & \cmark \\
    DexJoCo~\cite{wang2026dexjoco} & \xmark & \xmark & \cmark & \cmark & \xmark & \xmark & \cmark & \xmark & \cmark \\
    \midrule
    \textbf{DexMemArena (ours)} & \cmark & \cmark & \cmark & \cmark & \cmark & \cmark & \cmark & \cmark & \cmark \\
    \bottomrule
  \end{tabular*}
\end{table*}

\subsection{Robotic benchmarks for memory}
\label{sec:memory_benchmarks}

MemoryBench~\cite{fang2025sam2act}, LIBERO-Mem~\cite{chung2026liberomem}, MIKASA-Robo~\cite{cherepanov2026mikasa}, RoboMME~\cite{dai2026robomme}, and RMBench~\cite{chen2026rmbench} evaluate spatial recall, object tracking, and temporal dependencies, mainly with grippers.
RoboMemArena~\cite{lei2026robomemarena} adds subtask and keyframe annotations, while MEMOBench~\cite{sun2026memobench} evaluates memory storage, update, and compression during execution.
RuleSafe~\cite{wang2026vqmemory} extends evaluation to dexterous hands through 20 unlocking rules, focusing on component states and procedural progress.
BiDex-100~\cite{wang2026bidex100} tests recall of hidden object attributes and locations, memory of interaction order, and repetition counting through ten bimanual tasks.
DexJoCo~\cite{wang2026dexjoco} includes repetition counting within a broader suite for tool use and bimanual manipulation.
These dexterous benchmarks mainly evaluate visual recall and procedural tracking.
They provide limited coverage of how policies retain and update information when finger motion changes object states, blocks visual observations, and produces brief tactile signals.

\subsection{Embodied models with memory}
\label{sec:memory_models}

Embodied models retain task history through stored features, selected observations, or language.
MemoryVLA~\cite{shi2026memoryvla} retrieves visual and semantic features from a memory bank, while $\mu$VLA~\cite{cherepanov2026muvla} carries learned memory tokens across steps.
Hierarchical policies such as MemER~\cite{sridhar2025memer} and $\mathrm{Mem}_{0}$~\cite{chen2026rmbench} use earlier observations to guide subtask planning.
EventVLA~\cite{yang2026eventvla} predicts which visual events to preserve as keyframes for later decisions.
MEM~\cite{torne2026mem} combines recent video features with text summaries of earlier events, while SimpleMemVLA~\cite{yin2026simplememvla} directly uses sampled video history as context without a separate memory module.
LogLook~\cite{jiang2026loglookexecutiongroundedmemoryfrontiermodel} and the policy of Jedlicki et al.~\cite{jedlicki2026frontiervlmserverobot} use gpt-6-astra to act on episode history.
VQ-Memory~\cite{wang2026vqmemory} quantizes histories of robot joint states into compact tokens that help policies track task progress.
For tactile control, T-REX~\cite{niu2026trex} encodes recent force sequences to refine actions during dexterous manipulation.
DexMemer removes separate memory modules, next frame prediction, and large diffusion transformers (DiTs) to keep the policy lightweight, yet outperforms all five baselines in average success.

\section{DexMemArena}
\label{sec:dex_mem_arena}

\begin{figure*}[t]
    \centering
    \captionsetup[subfigure]{labelformat=parens,labelsep=space,skip=3pt,justification=centering,singlelinecheck=false,hypcap=true}
    \begin{subfigure}[t]{0.353535\textwidth}
        \centering
        \includegraphics[width=\linewidth,trim=0bp 0bp 320bp 0bp,clip]{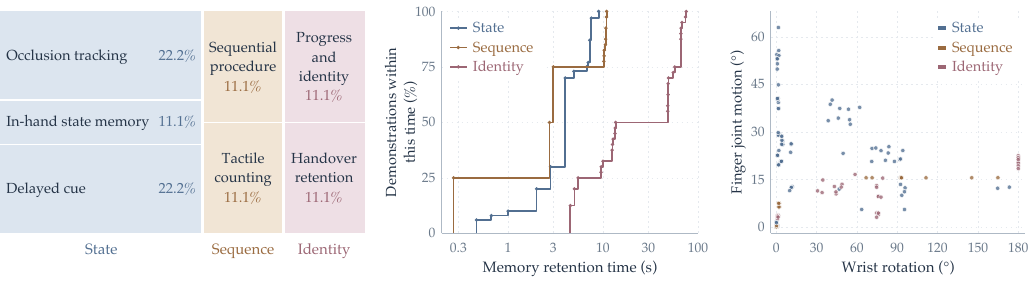}
        \caption{Memory coverage}
        \label{fig:memory_coverage}
    \end{subfigure}\hfill
    \begin{subfigure}[t]{0.317172\textwidth}
        \centering
        \includegraphics[width=\linewidth,trim=183bp 0bp 155bp 0bp,clip]{fig/benchmark_analysis.pdf}
        \caption{Memory retention}
        \label{fig:memory_retention}
    \end{subfigure}\hfill
    \begin{subfigure}[t]{0.296970\textwidth}
        \centering
        \includegraphics[width=\linewidth,trim=348bp 0bp 0bp 0bp,clip]{fig/benchmark_analysis.pdf}
        \caption{Dexterous interaction}
        \label{fig:dexterous_interaction}
    \end{subfigure}
    \caption{\textbf{Coverage and interaction statistics of DexMemArena.}}
    \label{fig:benchmark_analysis}
\end{figure*}

\subsection{Task taxonomy and design}
\label{sec:task_design}

DexMemArena contains 18 tasks organized into three memory categories and seven task patterns.
Each task runs in Isaac Lab with Marvin M6S CCS-696 arms and supports Revo2, Allegro, Inspire, and LEAP Hand V1 hands.
We create memory requirements by hiding earlier evidence, removing cues, or restoring the visible scene before later decisions.
\textbf{State memory} covers \textit{occlusion tracking}, which retains object locations or appearances across occlusion, \textit{in-hand state memory}, which tracks object orientation through finger occlusion and retains target orientations during manipulation, and \textit{delayed cue}, which recalls a target object or pose after its reference disappears.
\textbf{Sequence memory} covers \textit{sequential procedure}, which recalls demonstrated actions after the scene is reset, and \textit{tactile counting}, which accumulates relevant contacts or confirmed inputs.
Tactile feedback indicates whether a movement has reached the required distance, while memory preserves confirmed events to track progress and determine the next action.
\textbf{Identity memory} covers \textit{progress and identity}, which associates completed inspections with visually identical objects after visible signs of the interaction are removed, and \textit{handover retention}, which preserves object labels and updates which hand holds each object after the identifying cues disappear.

\subsection{Data statistics}
\label{sec:data_statistics}

The dataset contains 720 demonstrations across 18 tasks and four hand embodiments, with 10 episodes per task and embodiment.
The retention and interaction statistics in \cref{fig:benchmark_analysis} use the 180 successful Revo2 demonstrations.

State, sequence, and identity memory account for 55.6\%, 22.2\%, and 22.2\% of tasks, respectively (\cref{fig:memory_coverage}).
Retention, measured from the end of a cue or evidence event to the response, ranges from 0.27 to 75.33~s, with category medians of 4.00, 2.87, and 30.87~s, respectively (\cref{fig:memory_retention}).
In 43 of 180 demonstrations (23.9\%), finger motion reaches at least $10^\circ$ while wrist rotation stays below $5^\circ$, showing substantial finger articulation with limited wrist motion (\cref{fig:dexterous_interaction}).

\subsection{Evaluation protocol}
\label{sec:evaluation_protocol}

\textbf{Standard} uses each model's original instruction and observations, while \textbf{Ground Truth Memory (GT Memory)} appends the required memory as text during training and evaluation.
At evaluation, this text is provided from simulator state at the relevant task stage and updated as interactions progress.
Both settings use identical success criteria within the task time limit.
We average task success rates within each seed and report the mean $\pm$ standard error of the mean (SEM) across seeds.

\subsection{DexMemer}
\label{sec:dexmemer}

\begin{figure*}[t]
    \centering
    \includegraphics[width=\textwidth]{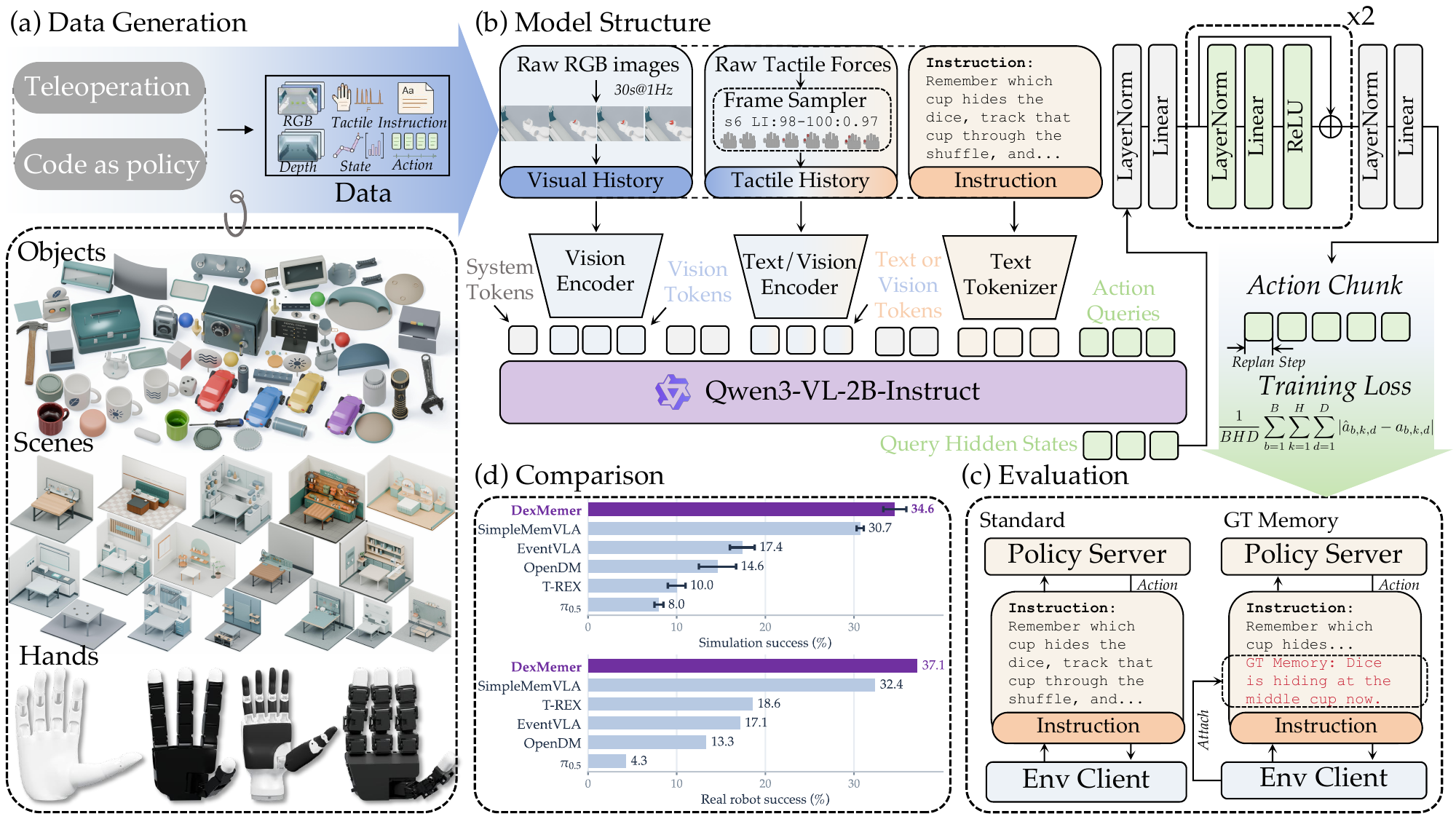}
    \caption{\textbf{Overview of DexMemArena and DexMemer.} (a) Demonstration collection. (b) Action prediction from instructions and visual and tactile histories. (c) GT Memory evaluation. (d) Success rates in simulation and on a physical robot.}
    \label{fig:method_overview}
\end{figure*}

\paragraph{Model overview.}
DexMemer uses a shared Qwen3-VL-2B-Instruct backbone to predict actions from a task instruction and visual and tactile histories (\cref{fig:method_overview}(b)).
Visual memory consists of head camera RGB images sampled at 1~Hz over the most recent 30~s.
A shared MLP maps the final hidden states at $H=50$ action query positions to actions specifying absolute wrist poses and finger joint targets of both hands.
The action dimension $D$ varies with the hand embodiment.
This direct prediction architecture keeps the policy lightweight, with no separate memory module, next frame prediction, or large diffusion transformer.

\paragraph{Tactile fusion.}
All variants use up to 30~s of past fingertip forces, processed identically during training and inference.
Let $\mathbf{f}_{t,j}\in\mathbb{R}^3$ be the force on finger $j$ at frame $t$.
We round its magnitude to the nearest 0.01~N,
\begin{equation}
    r_{t,j}=\operatorname{round}_{0.01}\!\left(\|\mathbf{f}_{t,j}\|_2\right).
    \label{eq:tactile_magnitude}
\end{equation}

Direct fusion samples the force history at 1, 3, or 5~Hz, counting backward from the current frame, and presents the samples in chronological order.
Each sample is represented as an image of both hands or a text line containing each fingertip's force magnitude.

Interval fusion detects brief contacts at the native rate of 15~Hz and updates the summary after each complete second.
For each finger, every maximal run of valid frames with $r_{t,j}>0$ within the history window defines a contact interval with inclusive endpoints $s_i$ and $e_i$.
We represent it by
\begin{equation}
    c_i=(j,s_i,e_i,p_i),\qquad
    p_i=\max_{s_i\leq t\leq e_i}r_{t,j},
    \label{eq:tactile_interval}
\end{equation}
where $p_i$ is the peak force.
Intervals are represented as a timeline image or text entries grouped by starting second.
We append tactile images to camera inputs or tactile text to the instruction, giving four variants with the same backbone and action head.

\section{Experiments}
\label{sec:experiments}

\paragraph{Experimental setup.}
We use Revo2 for the main simulation experiments.
Available observations include RGB and depth from one head and two wrist cameras, wrist poses, joint positions, and 3D fingertip forces.
Actions specify absolute wrist poses and finger joint positions at 15~Hz.
We evaluate DexMemer and five baselines, $\pi_{0.5}$, OpenDM, T-REX, SimpleMemVLA, and EventVLA.
All policies use RGB and language.
Among the baselines, only $\pi_{0.5}$, OpenDM, and SimpleMemVLA use proprioception.
For our memory benchmark, T-REX~\cite{niu2026trex} is the only tactile baseline known to us with memory support, though its tactile history is short.
DexMemer's default inputs are 30~s of visual history and up to 30~s of tactile history, both sampled at 1~Hz, with fingertip forces rendered as images.

We compare the baselines under Standard and GT Memory, preserving their original input modalities in Standard.
We evaluate all 18 tasks with 10 episodes per task per seed across three seeds and aggregate success rates as described in \cref{sec:evaluation_protocol}.
Bold marks the highest success rates, including ties, and full width tables underline the second highest.
Rankings use means when SEM is reported and exclude GT Memory columns, which remain unmarked.

We evaluate the same six policies using Marvin M6S CCS-696 arms and Wuji Hand 2 on seven physical tasks covering all seven memory patterns, with 30 trials per task.

We next examine memory requirements and policy performance, analyze memory design choices, and test whether the findings hold across robot platforms.

\begin{table*}[t]
  \centering
  \caption{\textbf{Baseline success rates (\%) on DexMemArena.} Values are mean $\pm$ SEM.}
  \label{tab:baseline_success_rates}
  \small
  \setlength{\tabcolsep}{2pt}
  \renewcommand{\arraystretch}{1.05}
  \newcommand{\score}[2]{\mbox{$#1$\,{\scriptsize$\pm#2$}}}
  \resizebox{\textwidth}{!}{%
  \begin{tabular}{@{}l*{5}{>{\cellcolor{black!12}}cc}@{}}
    \toprule
    \textbf{Task} & \multicolumn{2}{c}{\footnotesize $\pi_{0.5}$} & \multicolumn{2}{c}{\footnotesize \textbf{OpenDM}} & \multicolumn{2}{c}{\footnotesize \textbf{T-REX}} & \multicolumn{2}{c}{\footnotesize \textbf{SimpleMemVLA}} & \multicolumn{2}{c}{\footnotesize \textbf{EventVLA}} \\
    \cmidrule(lr){2-3}\cmidrule(lr){4-5}\cmidrule(lr){6-7}\cmidrule(lr){8-9}\cmidrule(lr){10-11}
    & {\footnotesize Standard} & {\footnotesize GT Memory} & {\footnotesize Standard} & {\footnotesize GT Memory} & {\footnotesize Standard} & {\footnotesize GT Memory} & {\footnotesize Standard} & {\footnotesize GT Memory} & {\footnotesize Standard} & {\footnotesize GT Memory} \\
    \midrule
    Shell Game & \score{6.7}{6.7} & \score{60.0}{11.5} & \score{40.0}{5.8} & \score{63.3}{6.7} & \score{\underline{46.7}}{3.3} & \score{63.3}{8.8} & \score{\mathbf{56.7}}{6.7} & \score{100.0}{0.0} & \score{36.7}{6.7} & \score{100.0}{0.0} \\[1.5pt]
    Rotary Occlusion Tracking & \score{6.7}{6.7} & \score{93.3}{3.3} & \score{\underline{40.0}}{0.0} & \score{100.0}{0.0} & \score{26.7}{6.7} & \score{43.3}{6.7} & \score{\mathbf{53.3}}{3.3} & \score{100.0}{0.0} & \score{23.3}{3.3} & \score{76.7}{6.7} \\[1.5pt]
    Tunnel Occlusion Tracking & \score{0.0}{0.0} & \score{3.3}{3.3} & \score{\underline{50.0}}{5.8} & \score{100.0}{0.0} & \score{3.3}{3.3} & \score{66.7}{6.7} & \score{\mathbf{66.7}}{20.3} & \score{100.0}{0.0} & \score{33.3}{3.3} & \score{100.0}{0.0} \\[1.5pt]
    Occluded Color Change & \score{\underline{36.7}}{8.8} & \score{90.0}{5.8} & \score{23.3}{8.8} & \score{100.0}{0.0} & \score{20.0}{5.8} & \score{16.7}{3.3} & \score{\mathbf{96.7}}{3.3} & \score{100.0}{0.0} & \score{13.3}{6.7} & \score{100.0}{0.0} \\[1.5pt]
    In-hand State Memory & \score{10.0}{5.8} & \score{16.7}{3.3} & \score{10.0}{0.0} & \score{43.3}{6.7} & \score{0.0}{0.0} & \score{3.3}{3.3} & \score{\mathbf{30.0}}{0.0} & \score{30.0}{11.5} & \score{\underline{26.7}}{3.3} & \score{36.7}{8.8} \\[1.5pt]
    Cube Direction & \score{3.3}{3.3} & \score{40.0}{10.0} & \score{\underline{20.0}}{11.5} & \score{30.0}{0.0} & \score{6.7}{3.3} & \score{16.7}{8.8} & \score{16.7}{6.7} & \score{43.3}{16.7} & \score{\mathbf{43.3}}{20.3} & \score{50.0}{10.0} \\[1.5pt]
    Delayed Cue & \score{\underline{33.3}}{12.0} & \score{30.0}{10.0} & \score{\underline{33.3}}{12.0} & \score{26.7}{8.8} & \score{30.0}{11.5} & \score{30.0}{10.0} & \score{\mathbf{43.3}}{14.5} & \score{13.3}{3.3} & \score{\mathbf{43.3}}{14.5} & \score{26.7}{8.8} \\[1.5pt]
    Cup Selection & \score{23.3}{3.3} & \score{23.3}{3.3} & \score{23.3}{3.3} & \score{30.0}{0.0} & \score{36.7}{3.3} & \score{20.0}{0.0} & \score{\mathbf{100.0}}{0.0} & \score{100.0}{0.0} & \score{\underline{56.7}}{3.3} & \score{53.3}{14.5} \\[1.5pt]
    Tool Replenishment & \score{13.3}{3.3} & \score{36.7}{8.8} & \score{\underline{20.0}}{0.0} & \score{46.7}{6.7} & \score{6.7}{6.7} & \score{0.0}{0.0} & \score{\underline{20.0}}{10.0} & \score{23.3}{3.3} & \score{\mathbf{23.3}}{6.7} & \score{56.7}{20.3} \\[1.5pt]
    Toy Order Picking & \score{\mathbf{3.3}}{3.3} & \score{0.0}{0.0} & \score{\underline{0.0}}{0.0} & \score{16.7}{12.0} & \score{\underline{0.0}}{0.0} & \score{6.7}{3.3} & \score{\underline{0.0}}{0.0} & \score{0.0}{0.0} & \score{\mathbf{3.3}}{3.3} & \score{13.3}{8.8} \\[1.5pt]
    \rowcolor{black!6}
    \textbf{Category average} & \score{13.7}{1.2} & \score{39.3}{2.2} & \score{26.0}{3.5} & \score{55.7}{0.9} & \score{17.7}{1.5} & \score{26.7}{2.3} & \score{\mathbf{48.3}}{1.8} & \score{61.0}{1.0} & \score{\underline{30.3}}{2.3} & \score{61.3}{2.3} \\[1.5pt]
    \midrule
    Sequential Procedure & \score{\underline{0.0}}{0.0} & \score{0.0}{0.0} & \score{\underline{0.0}}{0.0} & \score{3.3}{3.3} & \score{\underline{0.0}}{0.0} & \score{0.0}{0.0} & \score{\mathbf{20.0}}{10.0} & \score{6.7}{3.3} & \score{\underline{0.0}}{0.0} & \score{0.0}{0.0} \\[1.5pt]
    Safe Unlocking & \score{\underline{3.3}}{3.3} & \score{3.3}{3.3} & \score{\underline{3.3}}{3.3} & \score{43.3}{12.0} & \score{\underline{3.3}}{3.3} & \score{6.7}{6.7} & \score{\mathbf{10.0}}{0.0} & \score{46.7}{12.0} & \score{\underline{3.3}}{3.3} & \score{66.7}{8.8} \\[1.5pt]
    Counting Accumulation & \score{0.0}{0.0} & \score{0.0}{0.0} & \score{0.0}{0.0} & \score{96.7}{3.3} & \score{0.0}{0.0} & \score{0.0}{0.0} & \score{\mathbf{6.7}}{3.3} & \score{100.0}{0.0} & \score{\underline{3.3}}{3.3} & \score{46.7}{12.0} \\[1.5pt]
    Combination Unlocking & \score{\underline{0.0}}{0.0} & \score{0.0}{0.0} & \score{\underline{0.0}}{0.0} & \score{23.3}{13.3} & \score{\underline{0.0}}{0.0} & \score{0.0}{0.0} & \score{\mathbf{3.3}}{3.3} & \score{3.3}{3.3} & \score{\mathbf{3.3}}{3.3} & \score{6.7}{6.7} \\[1.5pt]
    \rowcolor{black!6}
    \textbf{Category average} & \score{0.8}{0.8} & \score{0.8}{0.8} & \score{0.8}{0.8} & \score{41.7}{5.8} & \score{0.8}{0.8} & \score{1.7}{1.7} & \score{\mathbf{10.0}}{2.9} & \score{39.2}{2.2} & \score{\underline{2.5}}{1.4} & \score{30.0}{1.4} \\[1.5pt]
    \midrule
    Progress and Identity & \score{\underline{0.0}}{0.0} & \score{0.0}{0.0} & \score{\underline{0.0}}{0.0} & \score{6.7}{3.3} & \score{\underline{0.0}}{0.0} & \score{0.0}{0.0} & \score{\mathbf{10.0}}{10.0} & \score{10.0}{5.8} & \score{\underline{0.0}}{0.0} & \score{30.0}{11.5} \\[1.5pt]
    Flashlight Inspection & \score{\mathbf{0.0}}{0.0} & \score{0.0}{0.0} & \score{\mathbf{0.0}}{0.0} & \score{0.0}{0.0} & \score{\mathbf{0.0}}{0.0} & \score{0.0}{0.0} & \score{\mathbf{0.0}}{0.0} & \score{0.0}{0.0} & \score{\mathbf{0.0}}{0.0} & \score{0.0}{0.0} \\[1.5pt]
    Handover Retention & \score{\mathbf{3.3}}{3.3} & \score{0.0}{0.0} & \score{\underline{0.0}}{0.0} & \score{0.0}{0.0} & \score{\underline{0.0}}{0.0} & \score{0.0}{0.0} & \score{\underline{0.0}}{0.0} & \score{0.0}{0.0} & \score{\underline{0.0}}{0.0} & \score{20.0}{10.0} \\[1.5pt]
    Battery Sorting & \score{\underline{0.0}}{0.0} & \score{0.0}{0.0} & \score{\underline{0.0}}{0.0} & \score{13.3}{6.7} & \score{\underline{0.0}}{0.0} & \score{6.7}{3.3} & \score{\mathbf{20.0}}{10.0} & \score{0.0}{0.0} & \score{\underline{0.0}}{0.0} & \score{26.7}{6.7} \\[1.5pt]
    \rowcolor{black!6}
    \textbf{Category average} & \score{\underline{0.8}}{0.8} & \score{0.0}{0.0} & \score{0.0}{0.0} & \score{5.0}{2.5} & \score{0.0}{0.0} & \score{1.7}{0.8} & \score{\mathbf{7.5}}{0.0} & \score{2.5}{1.4} & \score{0.0}{0.0} & \score{19.2}{4.2} \\[1.5pt]
    \midrule
    \rowcolor{black!6}
    \textbf{Average} & \score{8.0}{0.5} & \score{22.0}{1.3} & \score{14.6}{2.1} & \score{41.3}{2.1} & \score{10.0}{1.0} & \score{15.6}{1.7} & \score{\mathbf{30.7}}{0.4} & \score{43.1}{1.1} & \score{\underline{17.4}}{1.4} & \score{45.0}{2.0} \\[1.5pt]
    \bottomrule
  \end{tabular}%
  }
\end{table*}

\subsection{Do the tasks require information from earlier observations?}
\label{sec:memory_dependence}

\begin{figure}[t]
  \centering
  \includegraphics[width=\linewidth]{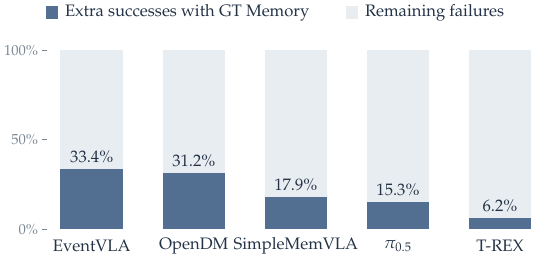}
  \caption{\textbf{Success gains with GT Memory.} Each bar represents a policy's Standard failures. Blue shows the net gain in successes as a share of those failures.}
  \label{fig:memory_failure_rates}
\end{figure}

Providing GT Memory improves average success across all five baseline policies, with gains ranging from 5.6 to 27.6 percentage points (\cref{tab:baseline_success_rates,fig:memory_failure_rates}).
On Shell Game, $\pi_{0.5}$, which receives only current observations and the task instruction in Standard, improves from 6.7\% to 60.0\% when GT Memory supplies the hidden target location.
On Counting Accumulation, SimpleMemVLA, which has no fingertip force input in Standard, improves from 2 of 30 successful episodes to 30 of 30 when supplied the contact count.
The count must be recalled three seconds after tapping ends, when current fingertip forces no longer reveal it.
These gains show the value of supplying earlier visual and tactile information after the original evidence disappears.

Final selections by the GT Memory SimpleMemVLA policy depend on the supplied memory content.
We keep its checkpoint fixed and intervene after shuffling in Shell Game and at the answer phase in Counting Accumulation.
Corrupted replaces the target location or count with a valid incorrect value while preserving the text template.
Equivalent rephrases the correct fact.
Each condition uses 30 episodes per task, with matched initializations and policy random seeds between Corrupted and Equivalent.
Under Corrupted, the policy follows the specified wrong target in all 30 episodes of each task, yielding no successful episodes (\cref{tab:memory_intervention}).
Equivalent yields 20/30 and 13/30 successes, respectively, compared with 30/30 for both tasks in the existing Correct evaluations.
Together, the task designs, gains from GT Memory, and memory content interventions provide quantitative evidence that \textbf{these tasks depend on earlier visual and tactile information}.

\begin{table}[t]
  \centering
  \caption{\textbf{Memory content interventions with a fixed GT Memory policy.} The first three rows report successful episodes out of 30. Correct uses the existing GT Memory evaluation. The last row reports episodes that follow the incorrect target under Corrupted, measured by first cup contact in Shell Game and valid key press in Counting Accumulation.}
  \label{tab:memory_intervention}
  \small
  \setlength{\tabcolsep}{4pt}
  \renewcommand{\arraystretch}{1.08}
  \begin{tabular*}{\linewidth}{@{\extracolsep{\fill}}lcc@{}}
    \toprule
    \textbf{Memory text} & \shortstack{Shell\\Game} & \shortstack{Counting\\Accumulation} \\
    \midrule
    Correct (existing) & \textbf{30/30} & \textbf{30/30} \\
    Corrupted & 0/30 & 0/30 \\
    Equivalent & 20/30 & 13/30 \\
    \midrule
    Follows incorrect target & 30/30 & 30/30 \\
    \bottomrule
  \end{tabular*}
\end{table}

GT Memory gains vary across tasks and policies.
On Counting Accumulation, SimpleMemVLA reaches 100.0\%, while $\pi_{0.5}$ and T-REX remain at 0.0\% under GT Memory.
All five policies also remain at 0.0\% on Flashlight Inspection, and SimpleMemVLA declines from 43.3\% to 13.3\% on Delayed Cue when moving from Standard to GT Memory (\cref{tab:baseline_success_rates}).
These differences highlight the challenge of using explicit remembered information for successful control.

\subsection{Which memory skills challenge current policies most?}
\label{sec:memory_skills}

\begin{figure}[t]
  \centering
  \includegraphics[width=\linewidth]{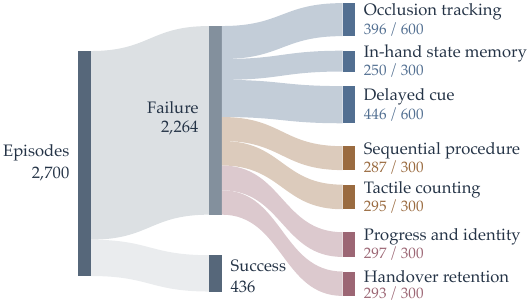}
  \caption{\textbf{Standard outcomes across five policies.} Band widths show episode counts, and right labels show failures/total per task pattern. Blue, brown, and rose denote state, sequence, and identity memory.}
  \label{fig:outcomes_by_memory_pattern}
\end{figure}

\textbf{Inspection progress tracking, tactile counting, and identity tracking through handover} are the most challenging memory patterns for current policies.
Across the five baseline policies, Standard success averages 1.0\%, 1.7\%, and 2.3\% on these patterns, respectively, compared with 34.0\% on occlusion tracking (\cref{fig:outcomes_by_memory_pattern}).
Inspection and handover require maintaining associations between earlier information and objects as their visible state or location changes.
Tactile counting requires accumulating relevant contacts and retaining the record after the signals disappear, yet most baselines lack tactile input.

\paragraph{Naively adding tactile history.}
To test whether adding tactile history resolves this difficulty, we augment SimpleMemVLA, the strongest Standard baseline, with fingertip force history as text.
We retain its backbone and 60~s visual window sampled at 2~Hz, and sample tactile history at 5~Hz during training and evaluation.
Control settings and success criteria are unchanged.
Average success on tactile counting remains at 5.0\%, while overall success decreases from 30.7\% to 29.3\% (\cref{tab:simplememvla_tactile}).
Simply appending tactile history therefore does not resolve the tactile counting challenge.

\begin{table}[t]
  \centering
  \caption{\textbf{Adding tactile history to SimpleMemVLA.} Success rates (\%) are mean $\pm$ SEM. Tactile counting averages the two tasks above it.}
  \label{tab:simplememvla_tactile}
  \small
  \setlength{\tabcolsep}{4pt}
  \renewcommand{\arraystretch}{1.08}
  \begin{tabular*}{\linewidth}{@{\extracolsep{\fill}}lcc@{}}
    \toprule
    \textbf{Task} & \textbf{No touch} & \textbf{Tactile text} \\
    \midrule
    Counting Accumulation & $\mathbf{6.7}\pm3.3$ & $3.3\pm3.3$ \\
    Combination Unlocking & $3.3\pm3.3$ & $\mathbf{6.7}\pm3.3$ \\
    \midrule
    Tactile counting average & $\mathbf{5.0}\pm2.9$ & $\mathbf{5.0}\pm2.9$ \\
    Overall & $\mathbf{30.7}\pm0.4$ & $29.3\pm1.3$ \\
    \bottomrule
  \end{tabular*}
\end{table}

\subsection{How much does DexMemer improve performance?}
\label{sec:dexmemer_performance}

\begin{figure}[t]
  \centering
  \includegraphics[width=\linewidth]{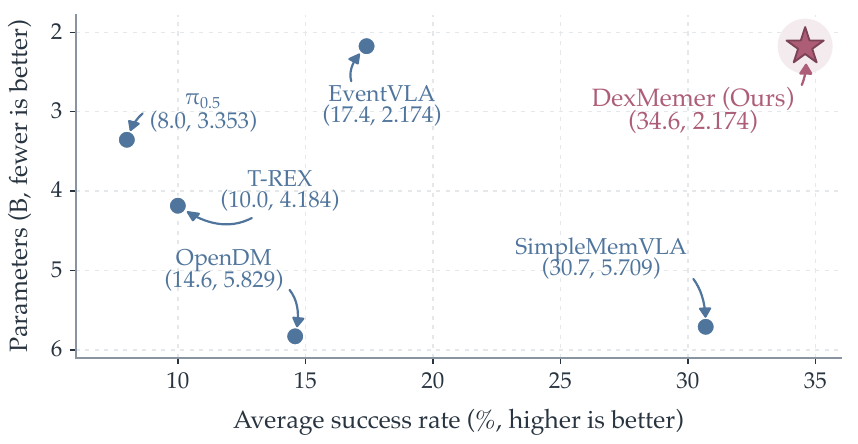}
  \caption{\textbf{Model size and overall success.} Baselines use Standard evaluation. Upper right indicates higher success with fewer parameters.}
  \label{fig:model_efficiency}
\end{figure}

DexMemer improves the sequence and identity memory abilities that challenge the baselines.
\textbf{DexMemer outperforms all five baselines with 34.6\% average success, exceeding SimpleMemVLA by 3.9 percentage points with about 62\% fewer parameters} (\cref{fig:model_efficiency}).

The largest advantage over SimpleMemVLA is in identity memory, where success reaches 29.2\% compared with 7.5\%, a gain of 21.7 percentage points (\cref{tab:baseline_success_rates,tab:tactile_fusion}).
Sequence memory also improves from 10.0\% to 15.8\%.
These gains address the sequence and identity memory challenges identified in \cref{sec:memory_skills}.

With visual history fixed, adding tactile history to DexMemer improves all three memory categories and raises overall success from 29.3\% to 34.6\% (\cref{tab:tactile_fusion}).
With tactile text at 5~Hz, DexMemer outperforms SimpleMemVLA (33.0\% versus 29.3\%), supporting our architecture's effectiveness in using tactile history (\cref{tab:simplememvla_tactile,tab:tactile_fusion}).

\begin{table}[!tbp]
  \centering
  \caption{\textbf{Current touch versus tactile history.} Success rates (\%) are mean $\pm$ SEM.}
  \label{tab:tactile_history}
  \small
  \setlength{\tabcolsep}{3pt}
  \renewcommand{\arraystretch}{1.1}
  \begin{tabular*}{\linewidth}{@{\extracolsep{\fill}}lcc@{}}
    \toprule
    \textbf{Tactile input} & \shortstack{Counting\\Accumulation} & \shortstack{Combination\\Unlocking} \\
    \midrule
    No touch & $0.0\pm0.0$ & $0.0\pm0.0$ \\
    Current only & $10.0\pm5.8$ & $0.0\pm0.0$ \\
    Image history, 1~Hz & $\mathbf{26.7}\pm6.7$ & $\mathbf{3.3}\pm3.3$ \\
    \bottomrule
  \end{tabular*}
\end{table}

\begin{table}[!b]
  \centering
  \caption{\textbf{Visual history length in DexMemer without tactile input.} Success rates (\%) are mean $\pm$ SEM.}
  \label{tab:history_length}
  \small
  \setlength{\tabcolsep}{2pt}
  \renewcommand{\arraystretch}{1.1}
  \begin{tabular*}{\linewidth}{@{\extracolsep{\fill}}lcccc@{}}
    \toprule
    \textbf{Window} & \textbf{State} & \textbf{Sequence} & \textbf{Identity} & \textbf{Overall} \\
    \midrule
    10~s & $33.0\pm2.9$ & $\mathbf{10.8}\pm1.7$ & $15.0\pm3.8$ & $24.1\pm0.5$ \\
    30~s & $38.7\pm0.9$ & $\mathbf{10.8}\pm1.7$ & $\mathbf{24.2}\pm2.2$ & $\mathbf{29.3}\pm1.0$ \\
    60~s & $\mathbf{39.0}\pm1.0$ & $10.0\pm2.9$ & $20.8\pm2.2$ & $28.5\pm1.6$ \\
    \bottomrule
  \end{tabular*}
\end{table}

\begin{table*}[!t]
  \centering
  \begin{minipage}{\textwidth}
  \caption{\textbf{Tactile context in DexMemer.} Success rates (\%) are mean $\pm$ SEM.}
  \label{tab:tactile_fusion}
  \small
  \setlength{\tabcolsep}{4pt}
  \renewcommand{\arraystretch}{1.1}
  \begin{tabular*}{\textwidth}{@{\extracolsep{\fill}}llcccc@{}}
    \toprule
    \textbf{Format} & \textbf{History} & \textbf{State} & \textbf{Sequence} & \textbf{Identity} & \textbf{Overall} \\
    \midrule
    No touch & None & $38.7\pm0.9$ & $10.8\pm1.7$ & $24.2\pm2.2$ & $29.3\pm1.0$ \\
    \midrule
    Text & Direct, 1 Hz & $38.7\pm4.1$ & $14.2\pm0.8$ & $22.5\pm1.4$ & $29.6\pm2.6$ \\
    Text & Direct, 3 Hz & $39.3\pm2.3$ & $\underline{15.8}\pm3.0$ & $25.8\pm4.2$ & $31.1\pm1.7$ \\
    Text & Direct, 5 Hz & $42.7\pm3.2$ & $15.0\pm1.4$ & $\underline{26.7}\pm3.0$ & $\underline{33.0}\pm2.5$ \\
    Text & Intervals & $41.3\pm4.5$ & $\underline{15.8}\pm4.2$ & $25.8\pm3.0$ & $32.2\pm1.7$ \\
    \midrule
    Image & Direct, 1 Hz & $\mathbf{44.3}\pm3.7$ & $\underline{15.8}\pm5.1$ & $\mathbf{29.2}\pm4.4$ & $\mathbf{34.6}\pm1.3$ \\
    Image & Direct, 3 Hz & $42.7\pm1.7$ & $\mathbf{16.7}\pm3.0$ & $18.3\pm4.6$ & $31.5\pm1.5$ \\
    Image & Direct, 5 Hz & $\underline{43.0}\pm5.0$ & $14.2\pm3.3$ & $25.0\pm2.9$ & $32.6\pm3.7$ \\
    Image & Intervals & $33.0\pm3.2$ & $14.2\pm4.4$ & $23.3\pm1.7$ & $26.7\pm1.2$ \\
    \bottomrule
  \end{tabular*}
  \end{minipage}
  \par\vspace{\floatsep}
  \begin{minipage}{\textwidth}
  \caption{\textbf{Physical robot success rates (\%).} Each task has 30 trials per policy.}
  \label{tab:real_robot}
  \small
  \setlength{\tabcolsep}{3pt}
  \renewcommand{\arraystretch}{1.12}
  \begin{tabular*}{\textwidth}{@{\extracolsep{\fill}}lcccccccc@{}}
    \toprule
    \textbf{Policy} & \shortstack{Shell\\Game} & \shortstack{In-hand\\State Memory} & \shortstack{Cup\\Selection} & \shortstack{Sequential\\Procedure} & \shortstack{Counting\\Accumulation} & \shortstack{Flashlight\\Inspection} & \shortstack{Handover\\Retention} & \textbf{Average} \\
    \midrule
    $\pi_{0.5}$ & 6.7 & 10.0 & 13.3 & 0.0 & 0.0 & 0.0 & 0.0 & 4.3 \\
    OpenDM & 46.7 & 13.3 & 16.7 & 0.0 & 0.0 & \textbf{16.7} & 0.0 & 13.3 \\
    T-REX & \textbf{66.7} & 3.3 & 26.7 & 6.7 & \underline{13.3} & 6.7 & \underline{6.7} & 18.6 \\
    SimpleMemVLA & \underline{60.0} & \underline{33.3} & \underline{83.3} & \textbf{23.3} & 10.0 & 6.7 & \textbf{10.0} & \underline{32.4} \\
    EventVLA & 26.7 & 20.0 & 56.7 & 0.0 & \underline{13.3} & 3.3 & 0.0 & 17.1 \\
    \midrule
    \textbf{DexMemer (Image, 1~Hz)} & 53.3 & \textbf{53.3} & \textbf{96.7} & \underline{13.3} & \textbf{33.3} & \underline{10.0} & 0.0 & \textbf{37.1} \\
    \bottomrule
  \end{tabular*}
  \end{minipage}
\end{table*}

\subsection{Which memory designs affect performance?}
\label{sec:tactile_fusion}
\label{sec:history_length}

To isolate the role of memory in these gains, we compare no touch, current touch, and tactile history while keeping the visual history fixed (\cref{tab:tactile_history}).
On Counting Accumulation, success rates are 0.0\%, 10.0\%, and 26.7\%, respectively.
History improves success over current touch in all three seeds, with a mean gain of 16.7 percentage points.

The effect of tactile sampling rate on overall success depends on how the history is represented.
We compare direct force samples at 1, 3, and 5~Hz and contact interval summaries, each encoded as text or images.
All variants use the same visual history.
Direct images achieve their highest overall success at 1~Hz (34.6\%), with higher rates providing no further gain (\cref{tab:tactile_fusion}).
Direct text instead improves from 29.6\% at 1~Hz to 33.0\% at 5~Hz.
For contact interval summaries, text achieves 32.2\% success compared with 26.7\% for images.

For visual history, a 30~s window achieves the highest overall success.
We train DexMemer without tactile input using visual windows of 10, 30, and 60~s (\cref{tab:history_length}).
Their overall success rates are 24.1\%, 29.3\%, and 28.5\%, respectively.
Sequence memory remains between 10.0\% and 10.8\%, showing that longer visual history alone does not improve sequence memory.

\subsection{Do the findings hold across hand embodiments and on a physical robot?}
\label{sec:real_robot}

DexMemer outperforms SimpleMemVLA across all four hand embodiments, with gains ranging from 1.9 to 4.8 percentage points (\cref{tab:hand_embodiments}).

\begin{table}[!htbp]
  \centering
  \caption{\textbf{Success across hand embodiments.} Success rates (\%) are mean $\pm$ SEM.}
  \label{tab:hand_embodiments}
  \small
  \setlength{\tabcolsep}{4pt}
  \renewcommand{\arraystretch}{1.1}
  \begin{tabular*}{\linewidth}{@{\extracolsep{\fill}}lcc@{}}
    \toprule
    \textbf{Hand} & \textbf{SimpleMemVLA} & \textbf{DexMemer} \\
    \midrule
    Revo2 & $30.7\pm0.4$ & $\mathbf{34.6}\pm1.3$ \\
    Allegro & $25.6\pm1.2$ & $\mathbf{30.4}\pm0.7$ \\
    Inspire & $31.1\pm1.2$ & $\mathbf{33.0}\pm1.3$ \\
    LEAP Hand V1 & $25.6\pm1.5$ & $\mathbf{28.5}\pm0.5$ \\
    \bottomrule
  \end{tabular*}
\end{table}

DexMemer achieves the highest average success on the physical robot at 37.1\%, compared with SimpleMemVLA's 32.4\%, a gain of 4.8 percentage points (\cref{tab:real_robot}).
On Counting Accumulation, DexMemer reaches 33.3\%, compared with 13.3\% for the strongest baselines, T-REX and EventVLA.

Physical results show similar baseline rankings and memory challenges to simulation.
Across the five baselines, simulated and physical average success rates on the same seven tasks have a Spearman rank correlation of $\rho=0.90$.
On these seven tasks, every baseline achieves higher success on state memory than on sequence or identity memory in both settings (\cref{tab:baseline_success_rates,tab:real_robot}).

\section{Conclusion}
\label{sec:conclusion}

We introduced DexMemArena, a benchmark for visual and tactile memory in dexterous manipulation, with 18 tasks spanning state, sequence, and identity memory.
We also presented DexMemer, which combines visual and tactile histories for action prediction.
Task designs, GT Memory comparisons, and memory content interventions show that these tasks depend on information from earlier observations.
DexMemer outperforms all five baselines in average success, reaching 34.6\% in simulation and 37.1\% on seven physical tasks.
Tactile counting and object identity tracking remain major challenges, motivating future methods that retain relevant contact events and maintain object identities through changing interactions.

\FloatBarrier
\section*{LLM Usage Statement}

We used claude-opus-5-5 to edit the text, gpt-6-astra to generate some DexMemArena robot actions and scene assets, and OpenAI Codex (gpt-6.2-astra) for preprint layout and cross references.
The authors take full responsibility for this work.

{
    \small
    \bibliographystyle{ieeenat_fullname}
    \bibliography{main}
}
\end{document}